%% file: main.tex
\documentclass[10pt,twocolumn,letterpaper]{article}

\usepackage[pagenumbers]{cvpr} 

\input{preamble}
\definecolor{cvprblue}{rgb}{0.21,0.49,0.74}
\usepackage[pagebackref,breaklinks,colorlinks,allcolors=cvprblue]{hyperref}

\def\confName{CVPR}
\def\confYear{2027}

\title{Contact Compensates for Occlusion: Adapting Pose Trackers with Contacts}

\newcommand{\method}{Contact CO.}
\newcommand{\website}{\url{https://contact-co.github.io}}
\newif\ifshownotes
\shownotesfalse

\author{
    Irmak Guzey$^{1,2}$ \quad
    Blake Chang$^{1}$ \quad
    Matthew Chang$^{2}$ \quad
    Jitendra Malik$^{2,3}$ \quad
    Homanga Bharadhwaj$^{2,4}$ \\[5pt]
    {\normalsize
    $^{1}$New York University \quad
    $^{2}$Amazon FAR \quad
    $^{3}$UC Berkeley \quad
    $^{4}$Johns Hopkins University} \\[18pt]
    {\href{https://contact-co.github.io/}{contact-co.github.io}} \vspace*{-0.5cm}
}

\begin{document}
\maketitle

\begin{strip}
\centering
\includegraphics[width=\linewidth]{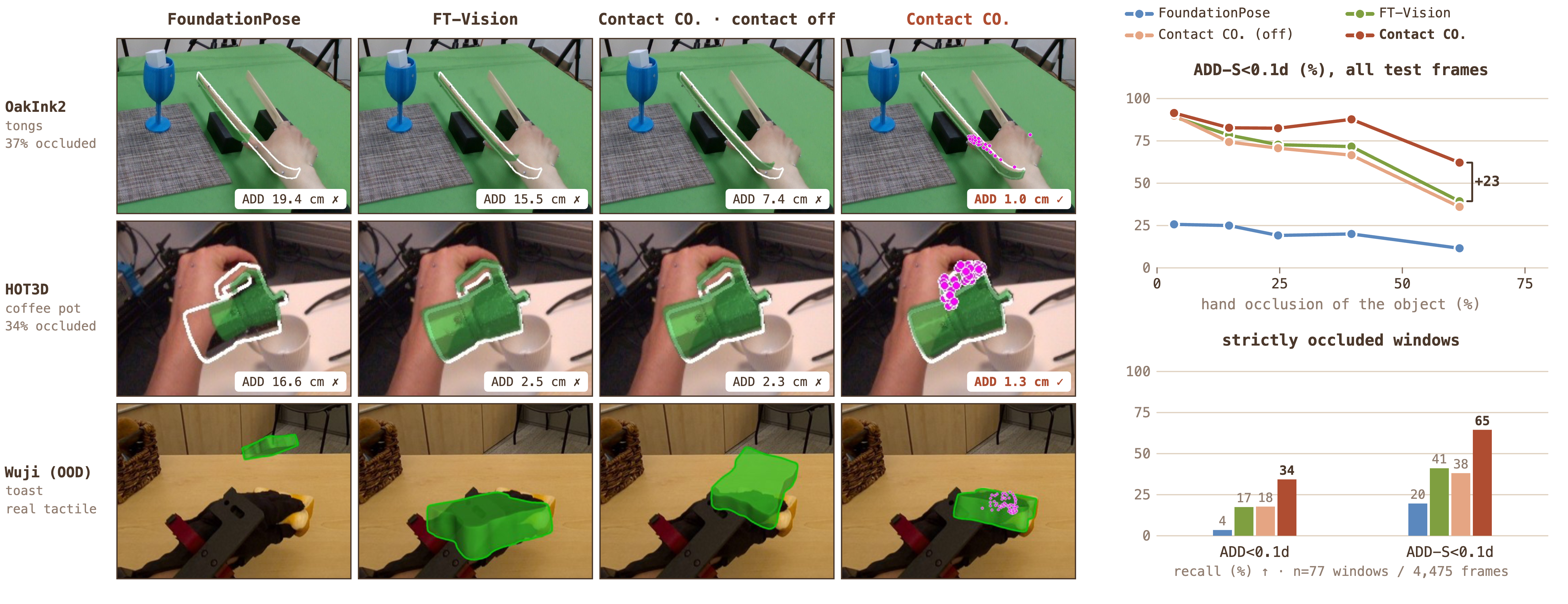}
\captionsetup{hypcap=false}
\captionof{figure}{\textbf{Contact compensates for occlusion.} We study how pretrained 6D object pose trackers can use contact information to improve tracking under occlusion. Our key insight is that contact and occlusion often occur together during manipulation: while the hand hides the object from view, 3D contact points constrain where it can be. In \method{}, we fine-tune FoundationPose~\cite{foundation-pose} with contact information extracted from existing motion-capture datasets~\cite{hot3d, arctic, oakink}. Qualitative comparisons (\textbf{left}) and quantitative results (\textbf{right}) show improved tracking under occlusion compared to pretrained FoundationPose, a vision-only fine-tuned baseline, and our model with contact disabled. The gains grow with occlusion, while performance remains comparable to the vision-only baseline when the object is largely visible. The bottom row shows a recording captured with Wuji tactile gloves and a Quest~3 headset (\cref{sec:experiments:wild}); this setting is entirely out-of-distribution, as the model is trained only on motion-capture data and has never seen the gloves, their tactile contacts, the camera, or the objects. }
\captionsetup{hypcap=true}
\label{fig:intro}%
\end{strip}

\input{sec/0_abstract}    
\input{sec/1_intro}
\input{sec/2_related_world}
\input{sec/3_method}
\input{sec/4_experiments}

\input{sec/5_discussions}


{
    \small
    \bibliographystyle{ieeenat_fullname}
    \bibliography{main}
}

\input{sec/6_appendix}

\end{document}

%% file: preamble.tex
\usepackage{cuted} 

\usepackage{currfile} 

\usepackage{caption} 

%% file: sec/0_abstract.tex
\begin{abstract}

6D object pose trackers often fail during hand-object interaction because the hand occludes the object. Yet when the hand pose is known, contact provides a strong 3D cue about the object's pose. We present \method{}, which fine-tunes FoundationPose~\cite{foundation-pose} to use this information for tracking under occlusion. We represent 3D contact points as an additional input channel aligned with the tracker's RGB-D crops and add a contact loss that aligns the predicted object surface with these points. We derive training contacts from hand and object geometry in existing motion-capture datasets~\cite{hot3d, arctic, oakink}, without collecting additional tactile data. On held-out motion-capture data, \method{} achieves 34.3\% ADD$<$0.1d recall in heavily occluded windows, compared to 17.5\% for a vision-only tracker fine-tuned on the same data and 3.5\% for pretrained FoundationPose. Its performance remains comparable to the vision-only tracker under little occlusion, and the model generalizes to held-out objects and unseen datasets. Finally, we apply the same model to real tactile input in a dataset collected with Wuji gloves~\cite{wuji-glove} and a Meta Quest~3 headset~\cite{quest}.  We will open-source our code, and videos of our qualitative results are available at \href{https://contact-co.github.io/}{contact-co.github.io}.
\end{abstract}

%% file: sec/1_intro.tex
\section{Introduction}
\label{sec:intro}

Accurate 3D environment modeling enables many applications in robot learning, as it allows data collection and training to scale in simulation. Recent work has made promising progress on this problem~\cite{kerr2024robot, torne2024reconciling, dai2024automated, salas2013slam}. Multi-view 3D state estimation is now well studied, with many strong results~\cite{labbe2020cosypose, mikevstikova2026alignpose}. Achieving comparable results from a single view, however, remains challenging because of the frequent occlusions in both human and robot data. Yet when contact information is available, the hand that occludes an object also provides a cue about its pose. Our key insight is to use this contact information to fine-tune pretrained 6D pose trackers, improving their performance under occlusion.

Object tracking from video is valuable for downstream applications because it greatly reduces the observation dimension, making robot policy learning faster and simpler. Early promising results focused on 2D tracking of either object masks~\cite{cutie, sam2} or points~\cite{co-tracker, tapir}, enabling visually robust robot policies to be learned directly from human data~\cite{hudor, track2act, point-policy, aina}. While effective, these approaches are limited to tracking object points and struggle when the object is occluded or has a complex shape. More recently, several works have shown that large-scale pretraining on synthetic trajectories can substantially improve 6D pose estimation and tracking given an object mesh~\cite{foundation-pose, any6d, sam3d}. These models have in turn enabled many robotic applications, including zero-shot sim-to-real transfer of robot policies~\cite{simtoolreal, kumar2021rma, qi2023hand, pinto2017asymmetric}. Despite their impact, they degrade when objects are heavily occluded, particularly during active interaction. This limitation is understandable, yet it arises precisely in the settings where these frameworks are needed most.

Occlusion is common in hand--object interaction: grasping an object often hides much of its surface. Humans use touch alongside vision to sense where an object is and how it moves. Contact can provide a similar cue for object tracking, particularly when visual evidence is limited. Prior work uses contact to localize objects and recover their shape, either measured directly with tactile sensors~\cite{tac2pose, midastouch, tactile-slam, neuralfeels} or inferred from hand--object geometry~\cite{grady2021contactopt, yang2021cpf, wen2020robust}. These approaches typically rely on instrumented robot hands or treat contact as a per-frame optimization constraint, rather than an input that pretrained 6D pose trackers can learn to use. Recent work has begun fine-tuning such trackers with contact~\cite{kinefuse}, but focuses on robot proprioception and simulated interactions. We instead study how pretrained trackers can learn to use contact from human interaction data.

We introduce \method{} (\textbf{Contact} \textbf{C}ompensates for \textbf{O}cclusion), which fine-tunes FoundationPose~\cite{foundation-pose} to take hand--object contact as an additional input. We rasterize 3D contact points into an extra channel aligned with the tracker's RGB-D crops and add a contact loss that encourages the predicted object surface to pass through these points. We derive training contacts from existing motion-capture hand--object datasets~\cite{hot3d, oakink, arctic} by identifying hand-mesh vertices near the object surface. This allows us to learn from human interactions without collecting additional tactile data. We evaluate \method{} on held-out recordings, held-out objects, and unseen datasets. We also collect a real-world dataset with Wuji tactile gloves~\cite{wuji-glove} and a Meta Quest~3~\cite{quest}, where the same model uses contacts measured by the gloves rather than derived from motion capture. Our main contributions and findings are:

\begin{enumerate}
 \item \textbf{Contact improves tracking under occlusion.}
    In heavily occluded windows, \method{} achieves 34.3\% ADD$<$0.1d recall, compared to 17.5\% for a vision-only tracker fine-tuned with the same data and training procedure. With little occlusion, the two models perform comparably (Section~\ref{sec:experiments:fp_comparison}).
    \item \textbf{Pretraining provides a strong starting point.}
    Fine-tuning the contact-channel tracker outperforms training it from scratch under the same sample budget. The fine-tuned models also generalize to held-out objects and unseen datasets (Sections~\ref{sec:experiments:scratch} and~\ref{sec:experiments:generalization}).
    \item \textbf{The contact representation supports real tactile input.}
    We apply the model trained on motion-capture-derived contact to tactile signals from Wuji gloves in our Quest~3 recordings, without training on glove data (Section~\ref{sec:experiments:wild}).
\end{enumerate}

Full quantitative results and additional qualitative analysis are provided in the Appendix (\cref{sec:app:tables,sec:app:wild}), and videos are available on our website (\website).

%% file: sec/2_related_world.tex
\section{Related Works}
\label{sec:related}

\noindent\textbf{Object Tracking from Video.}
Tracking an object's 6D pose from video turns each frame into a compact object state, making it a core building block for learning manipulation.
Early methods were trained for specific object instances~\cite{posecnn, densefusion, deepim, poserbpf, se3-tracknet}.
Large-scale synthetic training has since enabled methods that generalize to novel objects given their mesh~\cite{megapose, gigapose, foundpose}, most notably FoundationPose~\cite{foundation-pose}, which unifies pose estimation and tracking from RGB-D.
Other works remove the need for a mesh by reconstructing the object from images, either beforehand or while tracking~\cite{onepose, onepose-plus, gen6d, any6d, bundletrack, bundlesdf, sam3d}, or they skip 6D pose altogether and track 2D object masks~\cite{cutie, sam2} or point tracks~\cite{co-tracker, tapir}.
All of these rely on vision alone and degrade when the object is hidden, which is the norm when hands manipulate objects~\cite{bop2024, hot3d}.
We start from a pretrained tracker and give it a cue that remains available under occlusion.

Contact complements vision because it is most informative exactly when the object is occluded.
Prior work has used touch to localize objects and recover their shape~\cite{tac2pose, midastouch, tactile-slam}, fused it with vision to track objects held by robot hands~\cite{vita, neuralfeels, vita-zero}, and recently added it to pretrained pose trackers~\cite{vhop, kinefuse}.
Others infer contact from hand geometry and enforce it during optimization~\cite{wen2020robust, grady2021contactopt, yang2021cpf}.
These approaches either depend on sensorized robot hands, often trained in simulation, or treat contact as a per-frame constraint.
In contrast, we learn to use contact inside a pretrained tracker from human hand--object data, where contact comes for free from motion capture, and the same model accepts real touch from a tactile glove~\cite{stag, wuji-glove} at test time.

\noindent\textbf{Hand--Object Interaction Understanding.}
Recovering how hands and objects interact in 3D is central to learning manipulation from human data.
Prior work reconstructs hands and objects jointly from images and video~\cite{obman, hasson2020, homan, ihoi, diffhoi, ghop, hold} and estimates their poses jointly~\cite{hfl-net, keypoint-transformer, hoisdf}, supported by datasets with accurate 3D hand and object annotations~\cite{honnotate, dexycb, contactpose, arctic, oakink, hot3d, gigahands} and robust hand pose estimators~\cite{hamer, wilor}.
This setting is harder than generic object tracking because hand and object occlude each other by construction: the firmer the grasp, the less of the object is visible.
It also offers a cue that generic tracking lacks, since the hand constrains where the object can be, and reconstruction methods exploit this through contact terms~\cite{obman, toch}.
Rather than optimizing a reconstruction per sequence, we feed this cue into a pretrained 6D tracker as an input, so the hand informs the object pose directly.

%% file: sec/3_method.tex
\section{Method}
\label{sec:method}

\newcommand{\ftfull}{\textsc{FT-Full}\xspace}
\newcommand{\ftch}{\textsc{FT-Ch}\xspace}
\newcommand{\ftsep}{\textsc{FT-Sep}\xspace}
\newcommand{\ftvision}{\textsc{FT-Vision}\xspace}

\begin{figure}[t]
  \centering
  \includegraphics[width=\columnwidth]{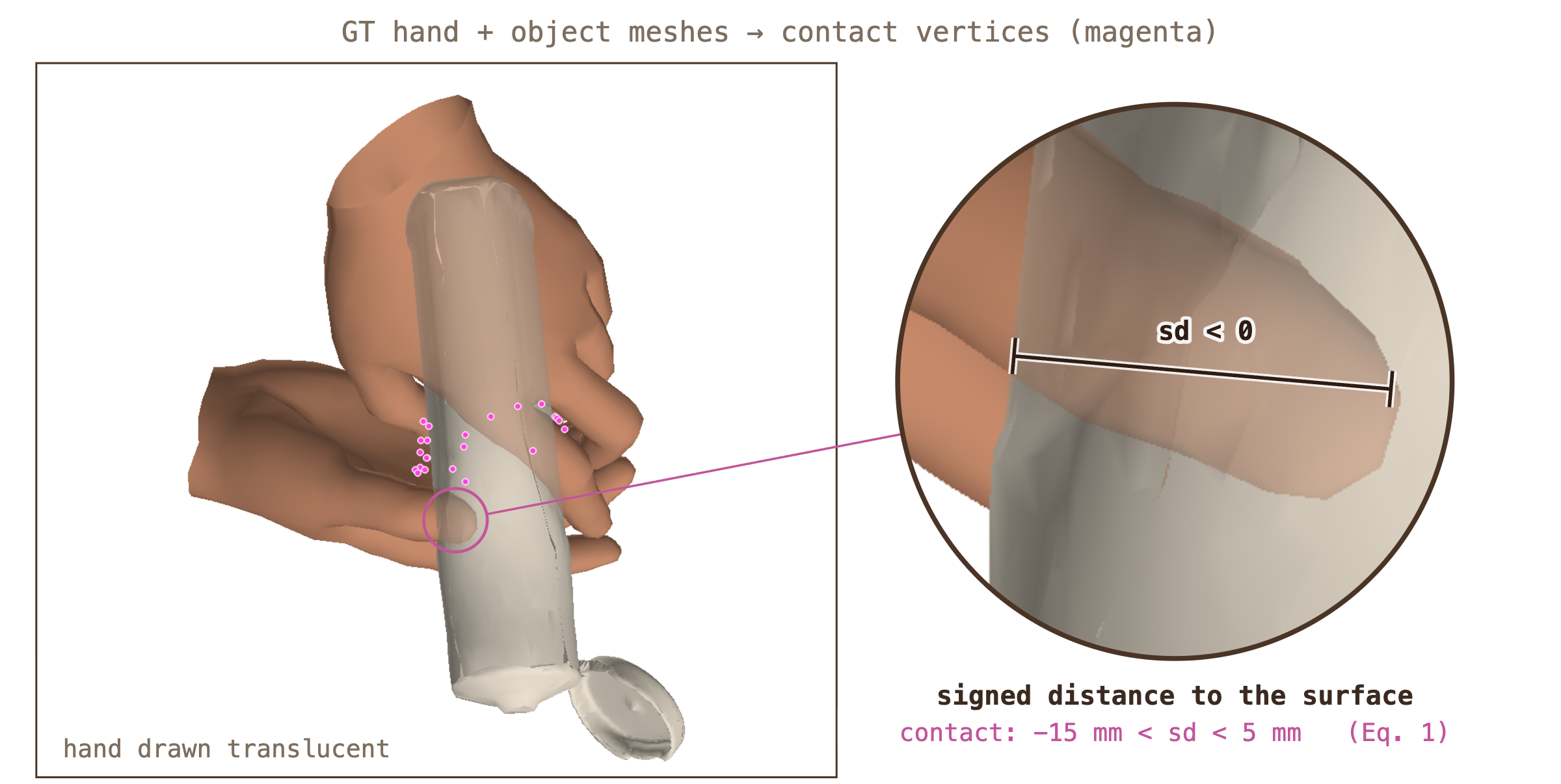}
  \caption{\textbf{Computing contact from motion capture.}
  Posed MANO hands (translucent terracotta) and the object mesh (cream). We select hand vertices within the contact band of \cref{eq:contact_def} as contact points (magenta, shown in the magnified grasp), providing contact information without a tactile sensor.}
  \label{fig:contact}
\end{figure}

\begin{figure*}[t]
  \centering
  \includegraphics[width=\linewidth]{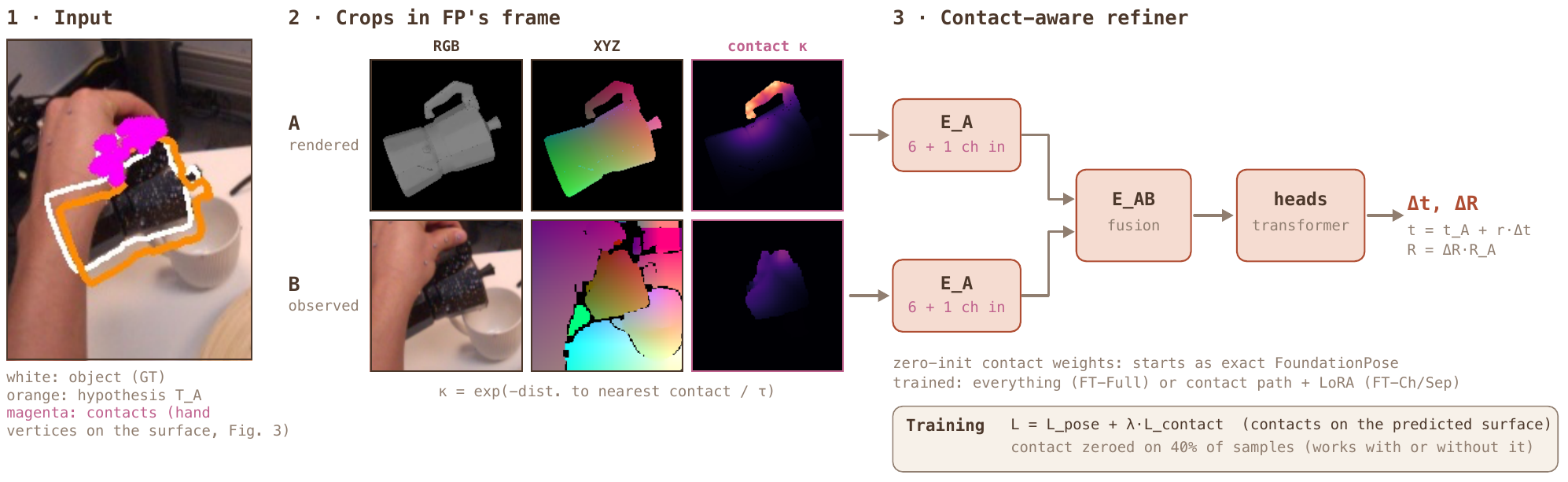}%
  \llap{\makebox[\linewidth][l]{%
    \raisebox{0.008\linewidth}[0pt][0pt]{\textcolor{white}{\rule{0.211\linewidth}{0.0298\linewidth}}}%
    \hspace{-0.109\linewidth}%
    \raisebox{0.0354\linewidth}[0pt][0pt]{\textcolor{white}{\rule{0.050\linewidth}{0.0143\linewidth}}}}}
  \caption{\textbf{Overview of \method{}}
  \emph{Left:} motion-capture datasets give accurate 3D hand and object poses, so we label the hand-mesh vertices on the object surface as contacts (magenta; \cref{fig:contact}).
  \emph{Middle:} for a pose hypothesis, FoundationPose crops a rendered (A) and an observed (B) RGB-XYZ image; we rasterize the contacts into both crops as an extra contact-map channel (\cref{eq:contact_map}).
  \emph{Right:} the contact-conditioned refiner predicts the pose update and is trained with FP's pose loss and a contact loss that keeps the contacts on the predicted surface; contact is dropped on 40\% of training samples.}
  \label{fig:method}
\end{figure*}

\method{} adapts a pretrained 6D object pose tracker to use hand-object contact.
We build on FoundationPose (FP)~\cite{foundation-pose}, which refines an object pose by comparing a rendering of the object with the observed RGB-D crop (\cref{sec:method:fp}).
We derive 3D contact points from motion-capture data (\cref{sec:method:contact}) and represent them as an additional image channel aligned with FP's inputs (\cref{sec:method:map}).
We compare three ways to incorporate contact, which differ in how much of the pretrained network we update (\cref{sec:method:arch}).
We train with FP's pose loss and a contact loss that encourages the predicted object surface to pass through the contact points.
During training, we drop the contact input on 40\% of samples so the model learns to track with and without it (\cref{sec:method:train}).
\cref{fig:method} gives an overview of the framework.

\subsection{Preliminaries: FoundationPose}
\label{sec:method:fp}

Given an object mesh $\mathcal{M}$ with diameter $d$ (radius $r=d/2$) and an RGB-D video, FP tracks the object pose $\mathbf{T}_t=(\mathbf{R}_t,\mathbf{t}_t)\in SE(3)$ by refining the previous frame's estimate.
For a pose hypothesis $\mathbf{T}_A=(\mathbf{R}_A,\mathbf{t}_A)$, it constructs two $160\times160$ crops around the projected object: a rendering of $\mathcal{M}$ at $\mathbf{T}_A$ (branch A) and the observed image (branch B).
Each crop contains six channels: RGB and an XYZ map. The XYZ map expresses each camera-frame 3D point $\mathbf{x}$ relative to the hypothesis as $\bar{\mathbf{x}}=(\mathbf{x}-\mathbf{t}_A)/r$.
The refiner (\cref{fig:arch}) encodes both branches with a shared CNN $E_A$ and fuses their features with a second CNN $E_{AB}$.
Two transformer heads predict translation and rotation updates, $\Delta\mathbf{t}$ and $\Delta\mathbf{R}$, giving the refined pose $\mathbf{t}=\mathbf{t}_A+r\,\Delta\mathbf{t}$ and $\mathbf{R}=\Delta\mathbf{R}\,\mathbf{R}_A$.
When no initial pose is available, FP samples rotation hypotheses, refines each one, and selects a candidate with a second network, the scorer.
Pretraining on large-scale synthetic data enables zero-shot tracking of novel objects, but performance degrades when a hand occludes the object (\cref{sec:experiments:fp_comparison}).

\subsection{Contact from motion capture}
\label{sec:method:contact}

We derive contact from multi-camera motion-capture datasets~\cite{hot3d,arctic,oakink}, which provide accurate MANO hand meshes~\cite{mano} and object poses (\cref{fig:contact}).
For each frame, we pose the object mesh and both hands and compute the signed distance $\mathrm{sd}_\mathcal{M}(\mathbf{v})$ from each of the 778 vertices $\mathbf{v}$ of each MANO hand to the object surface.
We label a vertex as a contact point when it lies within a narrow band around the surface:
\begin{equation}
  \mathcal{C}_t=\big\{\mathbf{v} : -15\,\text{mm} < \mathrm{sd}_\mathcal{M}(\mathbf{v}) < 5\,\text{mm}\big\},
  \label{eq:contact_def}
\end{equation}
where we collect vertices from both hands in the camera frame and subsample to at most 64 points per object and frame.
Multi-camera capture provides this contact information even when the tracked view is occluded.
We therefore construct the training contacts without tactile hardware.
At test time, the same representation supports contacts derived from motion capture (\cref{sec:experiments:fp_comparison}) or measured by a tactile glove (\cref{sec:experiments:wild}).

\subsection{Contact map}
\label{sec:method:map}

We represent the contact points $\mathcal{C}_t$ as a map aligned with FP's crops, so the tracker can use contact alongside the rendered and observed geometry.
We normalize each contact point in the same way as the XYZ map, $\bar{\mathbf{c}}_i=(\mathbf{c}_i-\mathbf{t}_A)/r$, and define the contact map at pixel $(u,v)$ as
\begin{equation}
  \kappa(u,v)=m(u,v)\,\exp\!\Big(-\frac{1}{\tau}\,\min_{i}\,\big\|\bar{\mathbf{x}}(u,v)-\bar{\mathbf{c}}_i\big\|\Big),
  \label{eq:contact_map}
\end{equation}
where $m$ is FP's pixel-validity mask and $\tau=0.25$ is measured in units of the object radius.
We compute a contact map for each branch.
The rendered map $\kappa_A$ is high where the hypothesized object surface lies near a contact point, providing a cue about how well the pose hypothesis aligns with contact.
The observed map $\kappa_B$ uses the observed XYZ map and indicates where hand--object contact occurs in the image.
We set $\kappa\equiv0$ when no contact occurs or the contact signal is unavailable.

\subsection{Incorporating contact into a pretrained tracker}
\label{sec:method:arch}

\begin{figure*}[t]
  \centering
  \includegraphics[width=\linewidth]{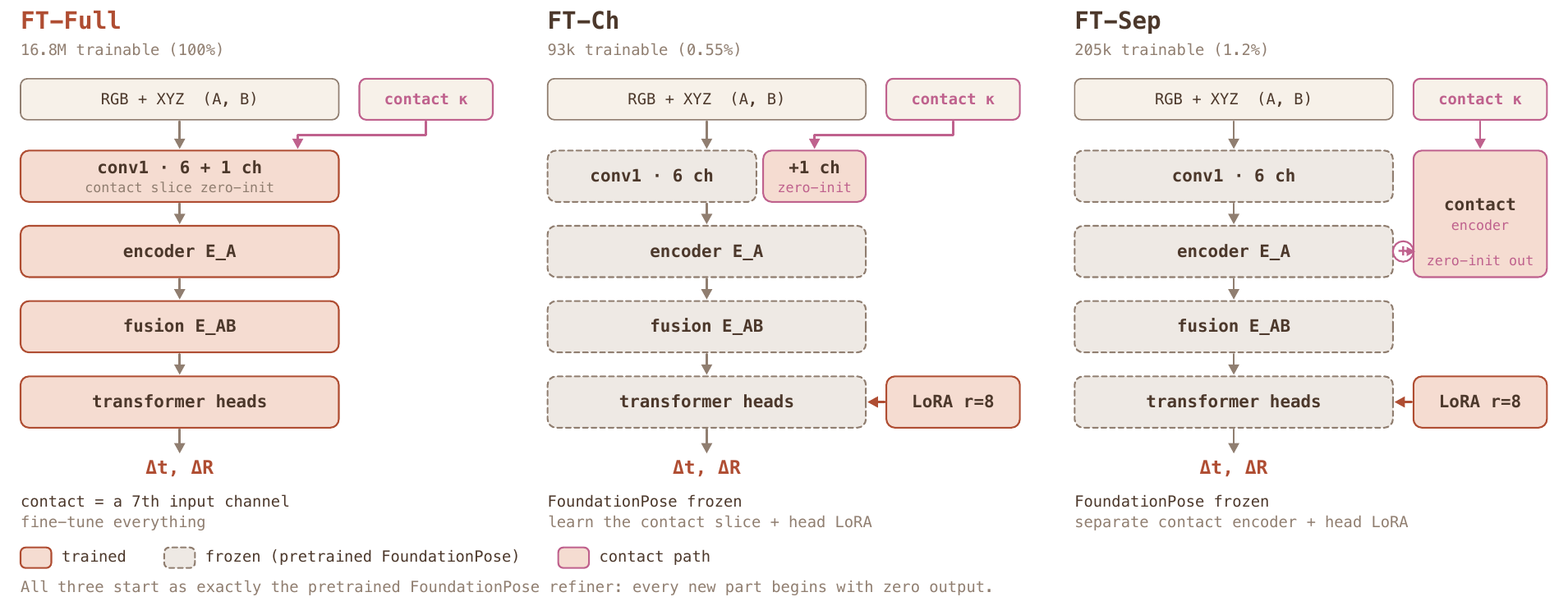}
  \caption{\textbf{Three ways to incorporate contact into the FoundationPose refiner.}
  Flame-colored components are trained, dashed gray components retain frozen pretrained weights, and pink denotes the contact pathway.
  \ftfull adds a seventh input channel with zero-initialized weights and fine-tunes all 16.8M parameters.
  \ftch freezes the pretrained weights and trains only the contact slice of the first convolution and rank-8 LoRA adapters on the two transformer heads (93k parameters).
  \ftsep uses a separate contact encoder with a zero-initialized output layer, adds its features to the frozen image features, and trains the same LoRA adapters (205k parameters).
  All three variants match the pretrained refiner at initialization.}
  \label{fig:arch}
\end{figure*}

We compare three ways to incorporate $\kappa$ into the refiner (\cref{fig:arch}), varying how much of the pretrained network we update.
In each variant, we initialize the new components to contribute zero output through a zero-initialized weight slice, output layer, or LoRA factor.
All three variants therefore match the pretrained FP refiner at initialization.

\noindent\textbf{\ftfull.}
We append $\kappa_A$ and $\kappa_B$ as a seventh channel to their respective branches and expand the first convolution of $E_A$ from six to seven input channels.
We fine-tune all 16.8M parameters, allowing the model to learn from contact while adapting its visual features to the target images and depth.

\noindent\textbf{\ftch.}
We use the same seven-channel network but freeze all pretrained weights.
We train only the contact slice of the first convolution (3{,}136 weights) and rank-8 LoRA adapters~\cite{lora} on the two transformer heads, for a total of 93k parameters (0.55\%).
This variant tests whether the model can use contact while keeping the pretrained visual features fixed.

\noindent\textbf{\ftsep.}
We keep the pretrained six-channel network frozen and process $\kappa$ with a separate contact encoder $g_\psi$.
This small CNN follows $E_A$'s stride schedule and ends in a zero-initialized $1\times1$ convolution.
We add its features to the frozen image features in each branch, $E_A(\mathbf{I})+g_\psi(\kappa)$, before fusion.
Together with the same LoRA adapters on the transformer heads, this variant trains 205k parameters (1.2\%).
It gives the contact pathway more capacity than \ftch while retaining the pretrained visual encoder.

Unless stated otherwise, \method{} denotes \ftfull trained with contact.
We also add the seventh contact channel to FP's scorer and fine-tune it with FP's ranking loss (\cref{sec:method:inference}).

\subsection{Training}
\label{sec:method:train}

\noindent\textbf{Data.}
We train on 662 sequences from HOT3D~\cite{hot3d}, ARCTIC~\cite{arctic}, and OakInk2~\cite{oakink} (134, 203, and 325 sequences, respectively), excluding held-out sequences and objects (\cref{sec:experiments:setup}) and one validation sequence per dataset. We track from a single RGB stream, using the egocentric camera for HOT3D and ARCTIC. Since these streams do not provide aligned depth, we estimate it with Depth Anything~3~\cite{depth-anything-3} and convert its canonical output to metric depth using the camera focal length. We correct the remaining per-sequence bias with a single offset: the median difference between the estimated depth and the ground-truth object surface over approximately 20 visible frames.
All models, including the baselines, receive the same estimated depth.
For articulated ARCTIC objects, we track the rigid base part. We divide each recording into \emph{interaction snippets}: per-object episodes in which the object is touched or moving, identified from the contact signal and the object's world-frame motion. These snippets form the units of training and evaluation and contain 744k frames, 97\% of which have contact.

\noindent\textbf{Hypotheses.}
Following FP, we generate a pose hypothesis $\mathbf{T}_A$ by perturbing the ground-truth pose $\mathbf{T}^*$ with a random rotation of up to $18^\circ$ and a translation that scales with $d$.
The refiner predicts the update that maps $\mathbf{T}_A$ back to $\mathbf{T}^*$.

\noindent\textbf{Losses.}
We retain FP's pose-refinement loss $\mathcal{L}_\text{pose}$~\cite{foundation-pose} and add a contact loss.
After applying the predicted update, we penalize the distance between the contact points and the object surface at the predicted pose $\hat{\mathbf{T}}$:
\begin{equation}
  \mathcal{L}_\text{contact}=\frac{1}{|\mathcal{C}|}\sum_{\mathbf{c}\in\mathcal{C}} d_\mathcal{M}\big(\hat{\mathbf{T}}^{-1}\mathbf{c}\big),
  \label{eq:contact_loss}
\end{equation}
where $d_\mathcal{M}$ gives the distance to the object surface from a precomputed distance field.
The total loss is $\mathcal{L}=\mathcal{L}_\text{pose}+\lambda\,\mathcal{L}_\text{contact}$, with $\lambda=1$.
The Appendix provides the distance-field implementation, dead zone, and clamp.

\noindent\textbf{Contact dropout.}
To train the model to track without contact, we set $\kappa$ to zero in both branches on 40\% of training samples and omit $\mathcal{L}_\text{contact}$ for those samples.
This exposes the model to missing contact during training.
For \ftsep, the trained encoder's biases produce a nonzero constant $g_\psi(\mathbf{0})$ even when the input map is zero.
We therefore remove the contact branch when evaluating \ftsep with contact disabled, rather than only zeroing its input.

\noindent\textbf{Contact augmentation.}
Motion-capture-derived contacts provide a clean training signal, but contacts measured by a glove or inferred from estimated hands can shift from the true contact locations, miss contacts, or include contact with the table or other fingers.
We therefore also study an optional contact-input augmentation for such contact sources.
With probability 0.5, we jitter each point, shift the entire contact patch, and drop up to half of the points.
With probability 0.3, we add spurious contact clusters off the object surface: on nearby surfaces, next to a true contact, or in free space.
We apply these augmentations only to the input; $\mathcal{L}_\text{contact}$ always uses the clean contacts.
The Appendix gives the augmentation parameters and shows that this training maintains comparable accuracy on clean contacts.
All other results, including the glove experiments of \cref{sec:experiments:wild}, use the model trained without augmentation.

\noindent\textbf{Optimization.}
We use AdamW with learning rates of $2\times10^{-5}$ for pretrained weights and $10^{-4}$ for new parameters, a batch size of 32, and frozen BatchNorm statistics.
We train the refiner for 100k steps (3.2M samples, approximately 12 hours on one L40S GPU) and the scorer for 40k steps.
Full optimization settings are in the Appendix.

\subsection{Inference}
\label{sec:method:inference}

We retain FP's tracking loop, refining each frame's pose with a contact map computed from that frame's contact points.
Frames without contact use $\kappa\equiv0$.
For registration without an initial pose, the fine-tuned scorer selects among pose candidates using logits adjusted by a contact-consistency penalty, given by the mean contact--surface distance in \cref{eq:contact_loss}.
We initialize the motion-capture evaluations from the ground-truth pose and therefore use only the refiner.

%% file: sec/4_experiments.tex
\section{Experiments}
\label{sec:experiments}

\newcommand{\cmark}{\checkmark}
\newcommand{\xmark}{$\times$}
\newcommand{\ci}[2]{{\scriptsize[#1,\,#2]}}

We evaluate \method{} to answer four questions: does contact improve tracking under occlusion (\cref{sec:experiments:fp_comparison}); does fine-tuning outperform training from scratch (\cref{sec:experiments:scratch}); does the model generalize to unseen objects, unseen datasets, and real tactile input (\cref{sec:experiments:generalization,sec:experiments:wild}); and how should we incorporate contact into the network (\cref{sec:experiments:arch})?
\subsection{Setup}
\label{sec:experiments:setup}

\noindent\textbf{Data, protocol, and metrics.}
For each dataset, we hold out entire recordings and three objects that never appear in training. The Appendix provides the full statistics and splits.
We measure hand occlusion as the fraction of object pixels covered by a hand, computed by rendering the ground-truth object and hands.
The median test frame is 5\% occluded on HOT3D and ARCTIC, compared to 23\% on OakInk2.
We initialize each model with the ground-truth pose at the start of each interaction snippet and track every subsequent frame.
All models receive the same RGB and estimated depth, and contact-aware variants receive the same contact points.
We report mean ADD in cm and, following FP~\cite{foundation-pose}, ADD and ADD-S recall at 10\% of the object diameter (ADD$<$0.1d, ADD-S$<$0.1d), averaged over objects.
The diameter-relative threshold allows comparison across objects of different sizes, while ADD-S accounts for object symmetry.

\noindent\textbf{Baselines.}
\emph{FoundationPose}~\cite{foundation-pose} uses the released pretrained weights.
\emph{\ftvision} fine-tunes FoundationPose with the same training procedure, data, schedule, and seed as \method{}, but without contact (contact dropout of 1 and $\lambda=0$).
Its contact weights receive no gradients, allowing us to separate the benefit of contact from that of fine-tuning.
\emph{\method{} (contact off)} uses our trained model with the contact input set to zero at test time.
\emph{Scratch} models (\cref{sec:experiments:scratch}) use the same networks trained from random initialization.
Unless noted otherwise, we use the union of HOT3D, ARCTIC, and OakInk2 for training. We provide detailed results in the Appendix.

\subsection{Contact improves tracking under occlusion}
\label{sec:experiments:fp_comparison}

\begin{figure*}[t]
  \centering
  \includegraphics[width=\linewidth]{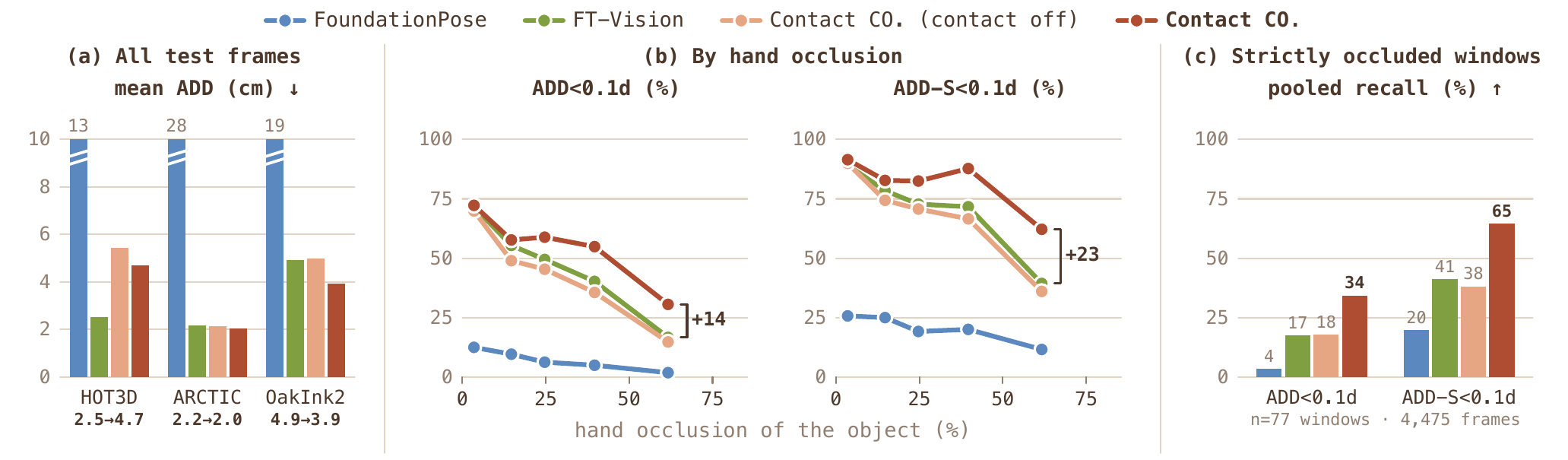}
  \caption{\textbf{Contact improves tracking under occlusion.}
  We initialize all models from the ground-truth pose.
  (a)~Mean ADD in cm, averaged over objects; lower is better. We truncate FoundationPose's bars at 10\,cm and show the errors for \ftvision $\to$ \method{} below each dataset.
  (b)~ADD$<$0.1d and ADD-S$<$0.1d recall over approximately 52k test frames, grouped by hand occlusion. Points mark the mean occlusion in each bin, and brackets show the gap between \method{} and \ftvision in the most occluded bin.
  (c)~Recall pooled across strictly occluded windows: at least eight consecutive frames with at least 50\% of the object covered by the hands. We restart each model from the ground-truth pose at the beginning of each window. The Appendix provides per-dataset results.}
  \label{fig:main_results}
\end{figure*}

\cref{fig:main_results} compares \method{} with the baselines.
Fine-tuning on interaction data substantially reduces FoundationPose's tracking error across all three datasets (\cref{fig:main_results}a).
Between the two fine-tuned models, contact lowers the mean ADD on OakInk2 (4.9 to 3.9\,cm) and ARCTIC (2.2 to 2.0\,cm) but raises it on HOT3D (2.5 to 4.7\,cm).
The HOT3D gap comes from two near-symmetric held-out objects, the flask and the plate, which \method{} tracks in a pose rotated about their symmetry axis: ADD penalizes this rotation while ADD-S does not, and on the remaining HOT3D objects the two models are on par (\cref{sec:experiments:qualitative}).
Most test frames are also only lightly occluded, so the all-frame average mostly reflects frames where vision alone suffices.
With little occlusion, \method{} and \ftvision perform comparably. As the hand covers more of the object, however, the advantage of contact grows (\cref{fig:main_results}b).
The improvement is clearest in strictly occluded windows, where we restart each model from the ground-truth pose at the start of the window to isolate tracking under occlusion.
Here, \method{} achieves 34.3\% ADD$<$0.1d recall, compared to 17.5\% for \ftvision, and improves ADD-S$<$0.1d recall from 41.1\% to 64.5\% (\cref{fig:main_results}c).
Setting contact to zero at test time reduces ADD$<$0.1d recall to 17.8\%, indicating that the improvement comes from the contact input itself.
The Appendix provides per-dataset results and the full occlusion analysis, including the effect of near-symmetric objects on HOT3D.

\subsection{Qualitative results and failure modes}
\label{sec:experiments:qualitative}

\begin{figure*}[t]
  \centering
  \includegraphics[width=\linewidth]{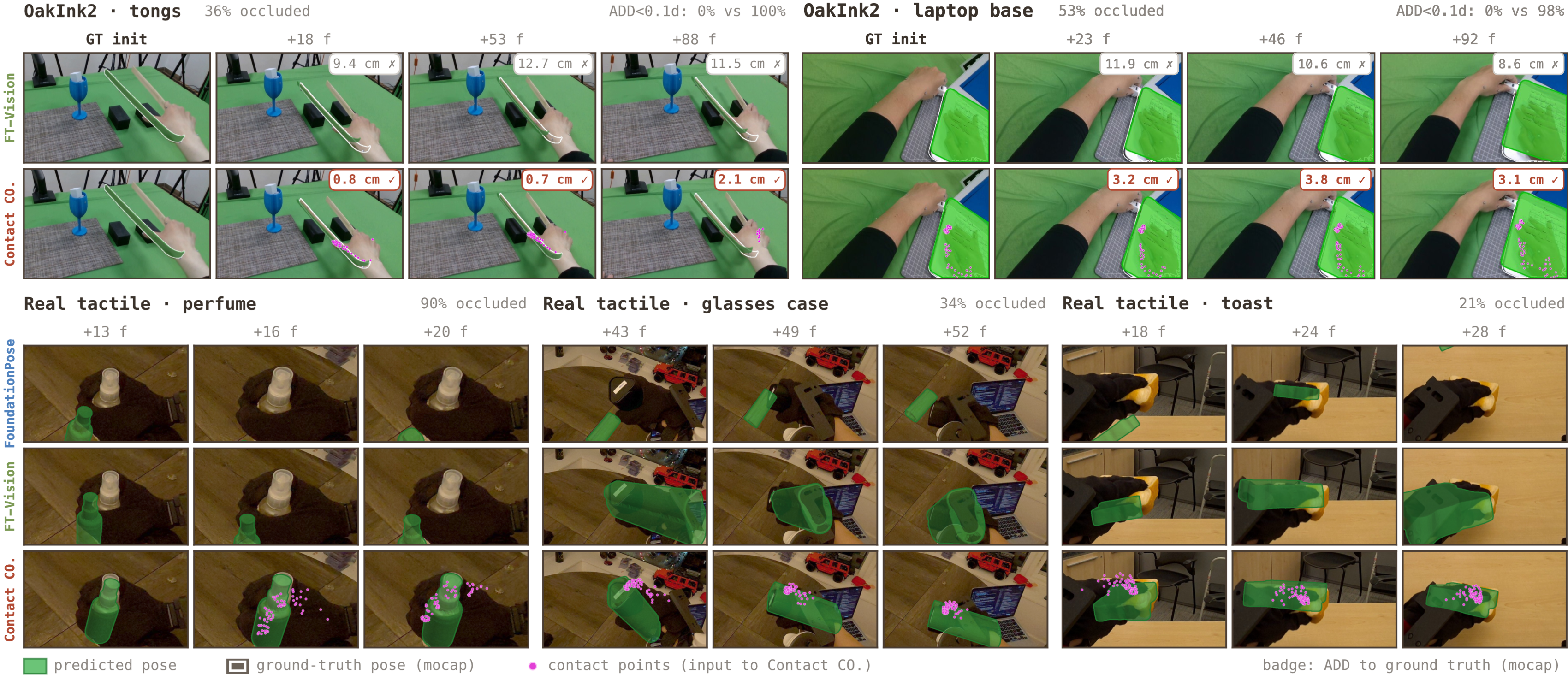}
    \caption{\textbf{Qualitative rollouts under hand occlusion.} Tracking results of \method{} compared with our baselines. The top two rows show results on the motion-capture datasets, and the bottom rows show results on the dataset we collected with Wuji gloves and a Quest~3 headset. Since the real dataset has no ground-truth poses, we provide only qualitative visualizations. \ftvision and FoundationPose lose the object under occlusion, whereas \method{} remains robust throughout, showing the benefit of contact.}
  \label{fig:qual}
\end{figure*}

\cref{fig:qual} shows representative occluded windows.
We observe two main failure modes.
\emph{Symmetric objects}: on the near-symmetric HOT3D flask and plate, \method{} sometimes locks onto a pose rotated about the symmetry axis.
Contact constrains the surface but not the rotation about it, so ADD drops while ADD-S does not; across independent training runs, which side of the flip a model lands on behaves like a coin flip (see the Appendix).
\emph{Contact quality}: \method{} trusts the contacts it is given, so inaccurate contacts pull the pose with them; we therefore evaluate with glove sensing (\cref{sec:experiments:wild}).

\begin{figure*}[t]
  \centering
  \includegraphics[width=\linewidth]{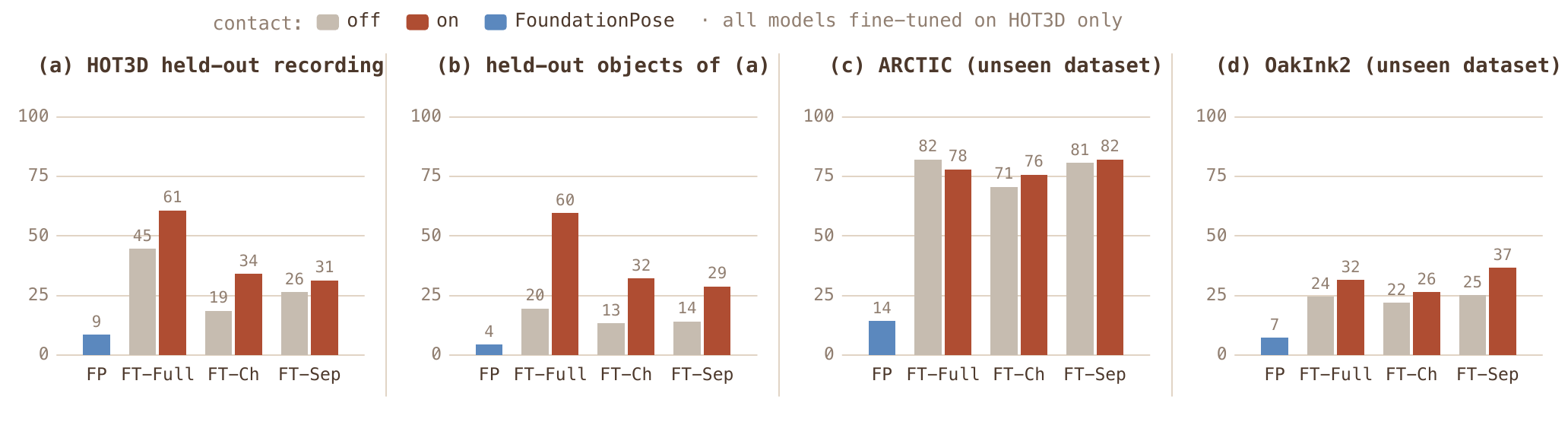}
  \caption{\textbf{Architectures and generalization} (ADD$<$0.1d, models fine-tuned on HOT3D only; gray = contact off, colored = contact on).
  (a)~The held-out HOT3D recording; (b)~its held-out objects: contact matters most on objects never seen in training; (c,\,d)~ARCTIC and OakInk2, never seen by these models: all three variants transfer, and contact keeps helping on the occluded OakInk2. ``Off'' for \ftsep removes the encoder in (a)/(b), zeroes the map in (c)/(d); full tables in the Appendix.}
  \label{fig:arch_transfer}
\end{figure*}

\subsection{Fine-tuning versus training from scratch}
\label{sec:experiments:scratch}

We train the same networks from random initialization, on the same data and with the same sample budget, with trainable BatchNorm and FoundationPose's own learning rate (full results in the Appendix).
Pretraining is the dominant factor: averaged over the three datasets, fine-tuning beats the scratch twin by +37 ADD$<$0.1d points for the vision-only network and by +22 for the contact-channel network.
Contact improves pose tracking under occlusion with or without pretraining: from scratch, adding the contact channel roughly doubles ADD$<$0.1d recall on OakInk2, the most occluded dataset (13.8\% to 27.4\%), and after fine-tuning the contact gain concentrates on the occluded frames (\cref{sec:experiments:fp_comparison}).
\subsection{Generalization to unseen datasets and objects}
\label{sec:experiments:generalization}

\noindent\textbf{Unseen datasets.}
\cref{fig:arch_transfer}c--d shows the performance of models trained only on HOT3D evaluated on ARCTIC and OakInk2 as held-out datasets.
All three variants show transfer, improving accuracy on both datasets.
Contact helps on OakInk2 for every architecture, so the networks learn to use contact geometry rather than statistics specific to HOT3D; on ARCTIC, which is close to the ceiling, contact does not change the result.

\noindent\textbf{Unseen objects.}
Fine-tuning also generalizes to objects that never appear in training: on the held-out objects of the datasets, the fine-tuned models nearly match their seen-object accuracy (see the Appendix).
In the HOT3D-only setting, the importance of contact is most pronounced (\cref{fig:arch_transfer}b): with contact, \ftfull is about as accurate on held-out objects as on seen ones, and without it most of that accuracy is gone, while seen objects barely change.
The held-out splits are small, so we read these as consistent trends rather than significant margins.

\begin{figure}[t]
  \centering
  \includegraphics[width=\columnwidth]{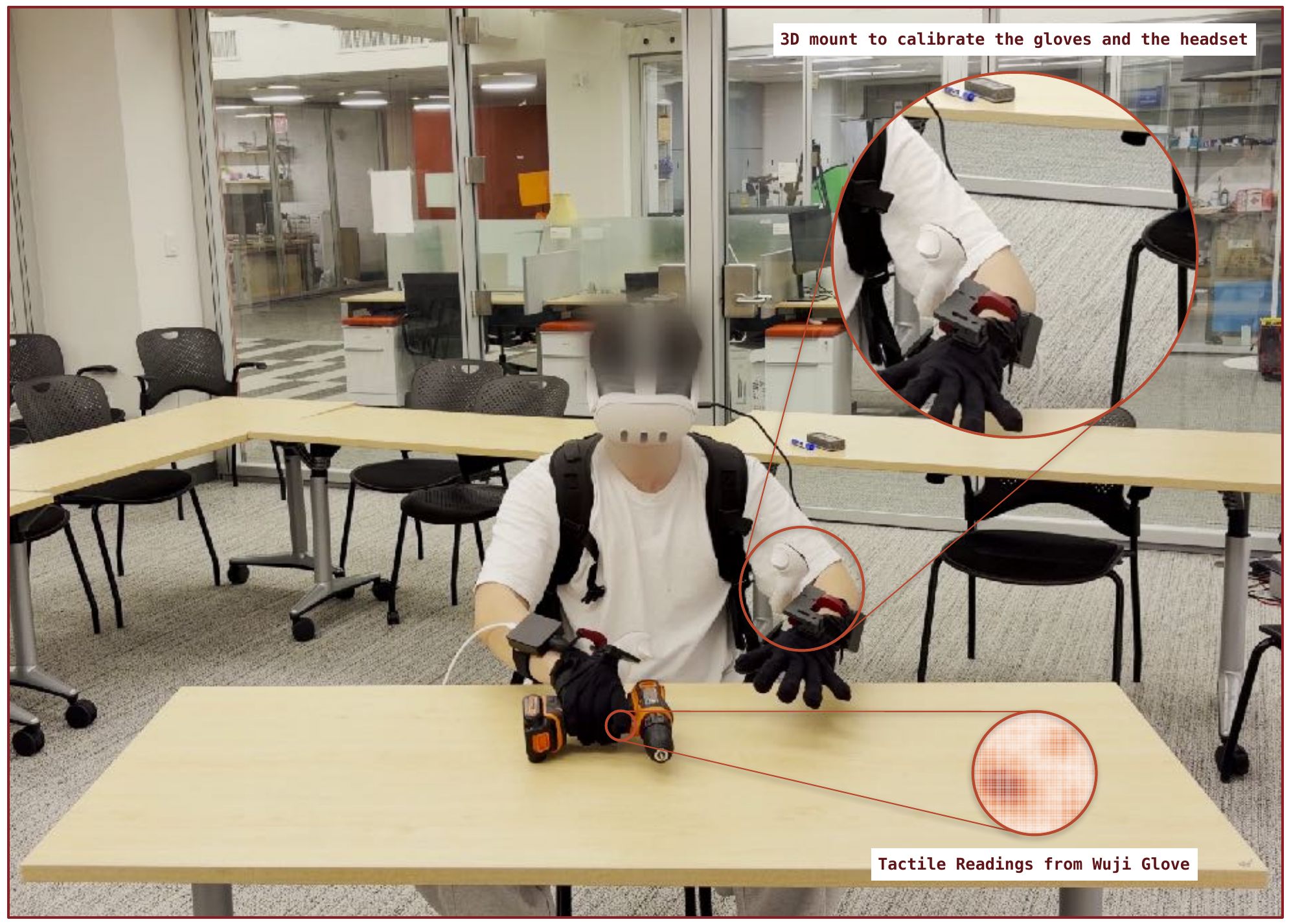}
  \caption{\textbf{Quest 3 + Wuji glove collection.}
  A backpack computer records the headset's stereo passthrough RGB and poses with both gloves' joint and taxel streams; each recording starts with a $\sim$20\,s scan of the still object for its metric mesh, then the demo.}
  \label{fig:wild_setup}
\end{figure}

\subsection{How should contact enter the network?}
\label{sec:experiments:arch}

\cref{fig:arch_transfer} also compares the three ways of injecting contact.
All three use contact: even \ftch, whose visual trunk is frozen, roughly doubles its accuracy with contact while training only 0.55\% of the parameters (\cref{fig:arch_transfer}a).
Beyond that, the variants mainly trade in-domain accuracy for transfer: \ftfull leads in domain, where it can also adapt its visual pathway to the target imagery and estimated depth, while on unseen datasets the three are close, with \ftsep transferring best to OakInk2 (\cref{fig:arch_transfer}c,\,d).
Since zeroing contact is not a clean vision-only control for these variants, we measure the benefit of contact against \ftvision throughout (see the Appendix).

\subsection{In-the-wild tracking with a tactile glove}
\label{sec:experiments:wild}

Finally, we test \method{} with real tactile sensing instead of mocap-derived contact (\cref{fig:wild_setup}).
The collector wears Wuji gloves~\cite{wuji-glove} and a Meta Quest~3~\cite{quest} and manipulates everyday objects on a tabletop: 40 recordings, 35 objects, including a deliberately hand-occluded split.
The headset provides stereo passthrough RGB ($1280\times960$, $\sim$18\,Hz) and poses; metric depth comes offline from the rectified pair.
Following aria2mesh~\cite{hug}, each object's metric mesh is reconstructed from the scan phase via click-prompted mask propagation and multi-view reconstruction, aligned to the stereo depth~\cite{sam3d,carion2026sam3}.
Each glove reports a 21-joint skeleton and a grid of tactile taxels at 120\,Hz; a MANO hand~\cite{mano} is fitted to the skeleton, and contact is measured by thresholding the taxel force readings.
Reference poses come from the pipeline's refined multi-frame tracks.
As they are not ground truth, we analyze this dataset qualitatively (\cref{fig:qual}, bottom): FoundationPose and \ftvision lose the occluded object, while \method{} stays on it.
The Appendix (\cref{sec:app:wild}) provides the qualitative analysis and our quantitative results, and all videos are available on our website (\website).

The model evaluated here is the \method{} model of \cref{sec:experiments:fp_comparison}, trained on motion-capture contacts only and without the contact augmentation of \cref{sec:method:train}; it takes the glove contacts as input without any adaptation.

%% file: sec/5_discussions.tex
\section{Discussion}
\label{sec:discussion}

We presented \method{}, which fine-tunes FoundationPose~\cite{foundation-pose} to use hand-object contact for tracking under occlusion. We derive training contacts from existing motion-capture datasets, without collecting additional tactile data. Our experiments show that contact complements vision: under heavy occlusion, \method{} nearly doubles the ADD$<$0.1d recall of an identically fine-tuned vision-only tracker, while maintaining comparable performance when the object is largely visible. We also apply the same model to contacts measured by a tactile glove, without training on glove data.

Our approach still requires an object mesh and depends on the accuracy of the contact input. Contact alone cannot resolve rotations about an object's symmetry axis, and inaccurate contacts can shift the predicted object pose. Estimating reliable contact from vision alone is therefore an important direction for future work. More broadly, the hand that occludes an object also constrains its pose through contact. Our results show how existing hand--object data can teach pretrained trackers to use this information, improving tracking in the interactions where visual evidence is limited. This offers a path toward more reliable object states for learning manipulation from human video.

%% file: sec/6_appendix.tex
\clearpage
\twocolumn[
  \centering
  \Large
  \textbf{\thetitle}\\
  \vspace{0.5em}Appendix \\
  \vspace{1.0em}
]
\appendix

\section{Data and splits}
\label{sec:app:data}

\begin{table}[h]
  \centering
  \small
  \setlength{\tabcolsep}{4pt}
  \resizebox{\columnwidth}{!}{%
  \begin{tabular}{@{}lccccc@{}}
    \toprule
    & train seq. & test snippets & test frames & held-out obj. & median occl. \\
    \midrule
    HOT3D~\cite{hot3d}   & 134 & 13  & 2{,}237  & 3 (4 snip.)   & 5.4\% \\
    ARCTIC~\cite{arctic} & 203 & 251 & 15{,}292 & 3 (109 snip.) & 4.7\% \\
    OakInk2~\cite{oakink}& 325 & 102 & 34{,}465 & 3 (6 snip.)   & 23.4\% \\
    \bottomrule
  \end{tabular}}
  \caption{\textbf{Motion-capture training and test data.}
  ``Median occl.'' is the median fraction of the object silhouette covered by the hands in test frames.}
  \label{tab:data}
\end{table}

\noindent\textbf{Held-out splits.}
\emph{HOT3D}: the recording \texttt{P0015} (13 snippets, 2{,}237 frames); the flask, puzzle toy, and bamboo plate never appear in training.
\emph{ARCTIC}: subject \texttt{s10}, plus every sequence of the held-out ketchup, notebook, and microwave.
\emph{OakInk2}: a seeded 10\% of the sequences; a USB stick, a plate, and a beaker are held out.

\noindent\textbf{Occlusion measure.}
Per frame we render the ground-truth object and both MANO hands with a shared depth test and count the fraction of object pixels whose nearest surface is a hand.
The same measure defines the occlusion bins of \cref{fig:main_results}b and the strictly occluded windows (occlusion $\geq$0.5 for $\geq$8 consecutive frames).

\section{Tracking under occlusion: detailed analysis}
\label{sec:app:occlusion}

\noindent\textbf{Per-dataset results.}
On OakInk2, the dataset with the most hand occlusion, contact lowers the error beyond \ftvision; on ARCTIC, whose objects are large and rarely occluded, the two fine-tuned models are indistinguishable (\cref{fig:main_results}a).
On HOT3D, \method{} has the higher mean ADD but the better ADD-S: it tracks two near-symmetric held-out objects (the flask and the plate) in a pose rotated about their symmetry axis, which ADD penalizes and ADD-S does not (\cref{sec:experiments:qualitative}); on the remaining objects the two models are on par.

\noindent\textbf{More occlusion, more benefit, and no cost without occlusion.}
\cref{fig:main_results}b bins every test frame by its hand occlusion.
When the hand covers little of the object, \method{} and \ftvision perform the same: adding contact does not degrade tracking where vision suffices.
As occlusion grows the vision-only model falls off while \method{} holds; the gap widens monotonically (brackets in \cref{fig:main_results}b).
With contact zeroed at test time the advantage disappears: \method{} (contact off) is no better than \ftvision in any bin, so the gain is carried by the contact input, not by a different fine-tuning path.

\noindent\textbf{Strictly occluded windows.}
The binned analysis carries tracking state into occlusion: a model may look good on an occluded frame only because it entered it with a good pose.
To isolate the occluded frames themselves, we extract every window of at least 8 consecutive frames in which the hands cover at least half of the object, re-initialize all models from ground truth at the window's first frame, and score only the window.
Pooled over the three datasets (\cref{fig:main_results}c), \method{} roughly doubles \ftvision in both ADD$<$0.1d and ADD-S$<$0.1d, and \ftvision is no better than \method{} with contact zeroed: inside heavy occlusion, vision-only fine-tuning and a zeroed contact channel are interchangeable, and only real contact input helps.
Per-dataset numbers, paired differences, and window counts are in \cref{tab:occluded}.

\section{Architecture variants}
\label{sec:app:arch}

\noindent\textbf{Adaptation versus a separate pathway.}
\ftfull is the strongest variant in domain, because it can also adapt the visual pathway to the target imagery and estimated depth.
On an unseen dataset, however, \ftsep is the best HOT3D-only model on OakInk2 (\cref{fig:arch_transfer}d).
This suggests that a separate contact pathway generalizes better than re-tuning the trunk, while full fine-tuning is preferable when the target domain is covered by training data.

\noindent\textbf{Evaluating without contact.}
For \ftsep, feeding a zero contact map is not a clean ablation: the trained encoder still outputs a constant feature offset, larger on average than the frozen image features, so ``zero contact'' still carries learned adaptation.
Removing the encoder branch gives the clean vision-only control, and under this control contact roughly doubles held-out-object recall (\cref{tab:arch}).
Zeroing contact also understates a vision-only model for \ftfull: a model trained to use contact does worse without it than a model never trained with it (\cref{tab:arch}).
We therefore measure the benefit of contact against \ftvision throughout.

\section{Full result tables}
\label{sec:app:tables}

\begin{table}[h]
  \centering
  \small
  \setlength{\tabcolsep}{3.5pt}
  \resizebox{\columnwidth}{!}{%
  \begin{tabular}{@{}llcccccc@{}}
    \toprule
    & & \multicolumn{2}{c}{HOT3D} & \multicolumn{2}{c}{ARCTIC} & \multicolumn{2}{c}{OakInk2} \\
    \cmidrule(lr){3-4}\cmidrule(lr){5-6}\cmidrule(lr){7-8}
    Network & Init. & ADD & ADD-S & ADD & ADD-S & ADD & ADD-S \\
    \midrule
    Vision only (6 ch.) & scratch & 31.7 & 79.0 & 37.5 & 65.4 & 13.8 & 47.3 \\
     & FP (\ftvision) & \textbf{68.8} & \textbf{95.0} & \textbf{84.0} & \textbf{95.4} & \textbf{41.0} & \textbf{70.4} \\
    \midrule
    Contact channel (7 ch.) & scratch & 34.1 & 88.6 & 58.3 & 88.7 & 27.4 & 71.1 \\
     & FP (\ftfull) & \textbf{52.7} & \textbf{97.0} & \textbf{83.3} & \textbf{96.3} & \textbf{50.4} & \textbf{82.2} \\
    \midrule
    Contact encoder & scratch$^\dagger$ & \textbf{36.3} & \textbf{87.1} & 60.2 & 88.4 & 33.9 & 73.1 \\
     & FP (\ftsep)$^\ddagger$ & 25.8 & 86.1 & \textbf{79.5} & \textbf{93.7} & \textbf{43.7} & \textbf{77.4} \\
    \bottomrule
  \end{tabular}}
  \caption{\textbf{Fine-tuning vs.\ training from scratch} (behind \cref{sec:experiments:scratch}; recall at 0.1d in \%, object mean, contact on where the network has it; same data and 3.2M-sample budget).
  Paired per-snippet margins of fine-tuning over scratch (ADD$<$0.1d): vision +32.0 \ci{+19.6}{+43.9} / +44.8 \ci{+40.1}{+49.4} / +29.5 \ci{+23.4}{+35.7} on HOT3D/ARCTIC/OakInk2; contact channel +12.1 \ci{$-$8.5}{+33.4} / +24.6 \ci{+20.9}{+28.4} / +24.2 \ci{+18.3}{+30.6}.
  From scratch, adding contact to the vision network gains +20.6 \ci{+16.5}{+24.7} on ARCTIC and +11.9 \ci{+7.0}{+17.0} on OakInk2.
  $^\dagger$Trunk trained. $^\ddagger$Trunk frozen, so this pair confounds initialization with trainability.}
  \label{tab:scratch}
\end{table}

\begin{table}[h]
  \centering
  \small
  \setlength{\tabcolsep}{3.5pt}
  \resizebox{\columnwidth}{!}{%
  \begin{tabular}{@{}lccccccc@{}}
    \toprule
    & & \multicolumn{3}{c}{ARCTIC (unseen)} & \multicolumn{3}{c}{OakInk2 (unseen)} \\
    \cmidrule(lr){3-5}\cmidrule(lr){6-8}
    Model (HOT3D only) & contact & ADD & ADD-S & med.\ (cm) & ADD & ADD-S & med.\ (cm) \\
    \midrule
    FoundationPose & -- & 14.2 & 34.1 & 23.7 & 7.2 & 17.2 & 15.1 \\
    \midrule
    \ftfull & on  & 78.1 & 93.0 & 2.6 & 31.6 & 57.9 & 7.0 \\
            & off & \textbf{82.2} & 92.6 & \textbf{2.4} & 24.5 & 44.5 & 9.0 \\
    \ftch   & on  & 75.9 & 94.0 & 3.1 & 26.5 & 59.7 & 6.6 \\
            & off & 70.7 & 93.7 & 3.5 & 21.9 & 42.5 & 10.8 \\
    \ftsep  & on  & \textbf{82.2} & \textbf{97.2} & 2.5 & \textbf{36.7} & \textbf{72.7} & \textbf{4.6} \\
            & off$^*$ & 80.9 & 94.8 & 3.4 & 25.0 & 49.2 & 6.8 \\
    \bottomrule
  \end{tabular}}
  \caption{\textbf{Transfer to unseen datasets} (behind \cref{fig:arch_transfer}c--d).
  Models fine-tuned only on HOT3D, evaluated on ARCTIC (5 sequences, 27 segments) and OakInk2 (10 sequences, 23 segments), neither seen in training.
  Recall at 0.1d in \%, object mean; med.: median ADD.
  $^*$Contact zeroed; for \ftsep this keeps the encoder's learned bias (\cref{sec:experiments:arch}).}
  \label{tab:transfer}
\end{table}

\begin{table*}[t]
  \centering
  \small
  \setlength{\tabcolsep}{4.5pt}
  \resizebox{\textwidth}{!}{%
  \begin{tabular}{@{}llrcccccccccc@{}}
    \toprule
    & & & \multicolumn{6}{c}{trained on HOT3D, tested on HOT3D \texttt{P0015}} & \multicolumn{3}{c}{trained on HOT3D+ARCTIC+OakInk2} \\
    \cmidrule(lr){4-9}\cmidrule(lr){10-12}
    Variant & contact & trainable & ADD & ADD-S & med.\ (cm) & rot.\ ($^\circ$) & held-out & seen & HOT3D & ARCTIC & OakInk2 \\
    \midrule
    FoundationPose & -- & -- & 8.6 & 41.0 & 12.4 & 68 & 4.3 & 12.8 & 8.2 & 15.7 & 6.8 \\
    \midrule
    \ftfull & on  & 16.8M (100\%) & \textbf{60.8} & \textbf{92.8} & \textbf{3.4} & \textbf{22} & \textbf{59.6} & 62.1 & \textbf{52.7} & \textbf{83.3} & \textbf{50.4} \\
            & off &               & 44.7 & 90.0 & 4.7 & 38 & 19.6 & \textbf{69.8} & 45.5 & 84.5 & 38.3 \\
    \ftch   & on  & 93k (0.55\%)  & 34.1 & 81.2 & 7.1 & 44 & 32.2 & 36.1 & 44.8 & 66.4 & 28.4 \\
            & off &               & 18.5 & 70.6 & 10.4 & 75 & 13.2 & 23.8 & 24.0 & 68.0 & 25.3 \\
    \ftsep  & on  & 205k (1.2\%)  & 31.3 & 88.2 & 6.1 & 52 & 28.8 & 33.9 & 25.8 & 79.5 & 43.7 \\
            & off (zeroed)  &   & 32.5 & 81.3 & 6.7 & 61 & 24.7 & 40.3 & 31.1 & 72.3 & 29.5 \\
            & off (removed) &   & 26.3 & 63.7 & 7.5 & 59 & 14.1 & 38.6 & -- & -- & -- \\
    \bottomrule
  \end{tabular}}
  \caption{\textbf{Architecture comparison} (behind \cref{fig:arch_transfer}).
  Left: HOT3D-only models on the held-out recording (ADD / ADD-S: recall at 0.1d in \%; med.: median ADD; rot.: median rotation error; held-out / seen: ADD$<$0.1d on held-out vs.\ seen objects).
  Right: ADD$<$0.1d of the same variants trained on the three-dataset union.
  With a frozen trunk, \ftch without contact stays close to FoundationPose, while contact nearly doubles its ADD$<$0.1d (18.5 $\to$ 34.1\%): the contact channel is used causally.
  For \ftsep, zeroing the contact map is not a clean ablation, because the trained encoder adds a constant offset ($1.6\times$ the frozen image features on average); ``removed'' drops the branch.}
  \label{tab:arch}
\end{table*}

\begin{table}[h]
  \centering
  \small
  \setlength{\tabcolsep}{3.2pt}
  \resizebox{\columnwidth}{!}{%
  \begin{tabular}{@{}llcccc@{}}
    \toprule
    & & FoundationPose & \ftvision & \method{} (off) & \method{} \\
    \midrule
    HOT3D (3 / 82)      & ADD  & 2.4 & 18.3 & 13.4 & 14.6 \\
                        & cm   & 14.3 & 4.9 & 6.0 & \textbf{4.1} \\
    ARCTIC (13 / 263)   & ADD  & 2.7 & 80.6 & 62.4 & \textbf{84.0} \\
                        & cm   & 12.9 & 2.5 & 4.6 & \textbf{1.9} \\
    OakInk2 (61 / 4{,}130) & ADD & 3.6 & 13.4 & 15.0 & \textbf{31.5} \\
                        & cm   & 11.3 & 6.0 & 5.7 & \textbf{3.9} \\
    \midrule
    pooled (77 / 4{,}475) & ADD & 3.5 & 17.5 & 17.8 & \textbf{34.3} \\
                        & ADD-S & 19.6 & 41.1 & 38.1 & \textbf{64.5} \\
                        & cm   & 11.5 & 5.8 & 5.7 & \textbf{3.8} \\
    \bottomrule
  \end{tabular}}
  \caption{\textbf{Strictly occluded windows, per dataset and pooled} (behind \cref{fig:main_results}c; windows / frames in parentheses; ADD = ADD$<$0.1d recall in \%, cm = frame-pooled mean ADD).
  Paired per-window differences, \method{} $-$ \ftvision: pooled +18.1 \ci{+8.8}{+27.3} ADD$<$0.1d and $-$1.9\,cm \ci{$-$2.7}{$-$1.2}; OakInk2 +22.7 \ci{+11.9}{+33.6}; \ftvision $-$ \method{}(off) pooled +0.5 \ci{$-$6.4}{+6.9}.}
  \label{tab:occluded}
\end{table}

\begin{table}[h]
  \centering
  \small
  \setlength{\tabcolsep}{3.2pt}
  \resizebox{\columnwidth}{!}{%
  \begin{tabular}{@{}llcccccc@{}}
    \toprule
    & & \multicolumn{2}{c}{HOT3D} & \multicolumn{2}{c}{ARCTIC} & \multicolumn{2}{c}{OakInk2} \\
    \cmidrule(lr){3-4}\cmidrule(lr){5-6}\cmidrule(lr){7-8}
    Training & contact & ADD & ADD-S & ADD & ADD-S & ADD & ADD-S \\
    \midrule
    clean contacts & on  & 52.7 & 97.0 & 83.3 & 96.3 & 50.4 & 82.2 \\
                   & off & 45.5 & 94.1 & 84.5 & 95.0 & 38.3 & 70.0 \\
    + augmentation & on  & 61.5 & 96.6 & 82.8 & 95.5 & 50.9 & 82.8 \\
                   & off & 63.9 & 94.2 & 82.8 & 94.4 & 39.5 & 68.2 \\
    \bottomrule
  \end{tabular}}
  \caption{\textbf{Contact augmentation is free on clean contacts} (object-mean recall at 0.1d in \%).
  Paired per-snippet differences, augmented $-$ clean (contact on, ADD$<$0.1d): ARCTIC $-$0.4 \ci{$-$1.5}{+0.6}, OakInk2 +0.1 \ci{$-$3.3}{+3.6}, HOT3D +2.5 \ci{$-$11.4}{+19.9}.
  The contact gain on OakInk2 is retained: on $-$ off +10.0 \ci{+6.0}{+14.2} after augmentation vs.\ +10.4 \ci{+6.5}{+14.7} without.
  The HOT3D ADD difference is the near-symmetric flask: whether a run tracks it flipped behaves like a coin flip across independent trainings (ADD$<$0.1d on the flask 7\% vs.\ 96\% here, ADD-S $\approx$93 for both), which is why we read HOT3D through ADD-S and the object mean.}
  \label{tab:contactaug}
\end{table}

\section{In-the-wild evaluation: videos, qualitative analysis, and quantitative results}
\label{sec:app:wild}

\noindent\textbf{Protocol.}
The dataset of \cref{sec:experiments:wild} contains 40 recordings of 35 objects in three sessions: two tabletop sessions (7 and 27 recordings) and a deliberately hand-occluded session (6 recordings).
No ground-truth poses exist; the only reference is the collection pipeline's own refined multi-frame tracks, produced by a FoundationPose-family tracker.
We compare the four models of \cref{sec:experiments:fp_comparison} (glove contacts as input to \method{}) under four protocols:
\emph{snippets} --- up to three grasp windows per recording, every model initialized from the reference pose at the window start;
\emph{seg-100} --- 100-frame segments with reference initialization;
\emph{reg-100} --- the same segments, but each model registers its own initial pose with FoundationPose's registration step and its own refiner;
and \emph{full demo} --- the entire demonstration from a single reference initialization, with no re-initialization.

\noindent\textbf{These numbers compare runs, not accuracy.}
Because the reference is itself a FoundationPose track, ``distance to reference'' structurally favors the pretrained model: on reference-initialized snippets, stock FoundationPose nearly re-traces its own reference family (\cref{tab:wild}, top), which is agreement, not accuracy.
This is why the main paper analyzes this dataset qualitatively, and why the overview video on our website shows no error numbers on the real-tactile clips.
With that caveat, three observations survive:
(i)~within the identically fine-tuned family, where the reference bias cancels, the ordering on the largest session follows the contact input: \method{} 7.4 $<$ contact-off 7.8 $<$ \ftvision 8.1\,cm median ADD;
(ii)~when every model must register its own initialization (reg-100), removing the shared-reference advantage, contact nearly halves the error on the occluded session (7.6 vs.\ 13.6/14.3\,cm);
(iii)~in long-horizon full-demo tracking the fine-tuned models beat stock FoundationPose on every session --- the pretrained model drifts off and loses objects it is never re-initialized onto.

\begin{table}[h]
  \centering
  \small
  \setlength{\tabcolsep}{3.2pt}
  \resizebox{\columnwidth}{!}{%
  \begin{tabular}{@{}lcccc@{}}
    \toprule
    & FoundationPose & \ftvision & \method{} (off) & \method{} \\
    \midrule
    \multicolumn{5}{@{}l}{\emph{snippets (reference init)}}\\
    \quad tabletop A (7)  & \textbf{4.2} & 5.1 & 4.5 & 4.9 \\
    \quad tabletop B (27) & \textbf{6.6} & 8.1 & 7.8 & 7.4 \\
    \quad occluded (6)    & \textbf{3.8} & 6.3 & 5.9 & 6.1 \\
    \midrule
    \multicolumn{5}{@{}l}{\emph{seg-100 (reference init)}}\\
    \quad tabletop A      & \textbf{4.0} & 5.8 & -- & 4.2 \\
    \quad tabletop B      & \textbf{7.1} & 8.4 & -- & 7.8 \\
    \quad occluded        & 12.1 & 8.0 & -- & \textbf{7.9} \\
    \midrule
    \multicolumn{5}{@{}l}{\emph{reg-100 (each model registers its own init)}}\\
    \quad tabletop A      & \textbf{10.4} & 12.1 & -- & 12.1 \\
    \quad tabletop B      & \textbf{10.1} & 13.0 & -- & 11.5 \\
    \quad occluded        & 13.6 & 14.3 & -- & \textbf{7.6} \\
    \midrule
    \multicolumn{5}{@{}l}{\emph{full demo (single reference init, no re-init)}}\\
    \quad tabletop A      & 9.8 & 9.6 & -- & \textbf{9.2} \\
    \quad tabletop B      & 20.3 & \textbf{13.8} & -- & \textbf{13.8} \\
    \quad occluded        & 19.4 & \textbf{15.3} & -- & 16.3 \\
    \bottomrule
  \end{tabular}}
  \caption{\textbf{Real-tactile tracking vs.\ the pipeline reference} (median ADD in cm; lower is better; bold = best per row).
  The reference is produced by a FoundationPose-family tracker, so reference-initialized protocols structurally favor stock FoundationPose (\cref{sec:app:wild}); the fair comparisons are within the fine-tuned family, under self-registered initialization (reg-100), and over full demos.}
  \label{tab:wild}
\end{table}

\begin{figure*}[p]
  \centering
  \includegraphics[width=0.98\textwidth]{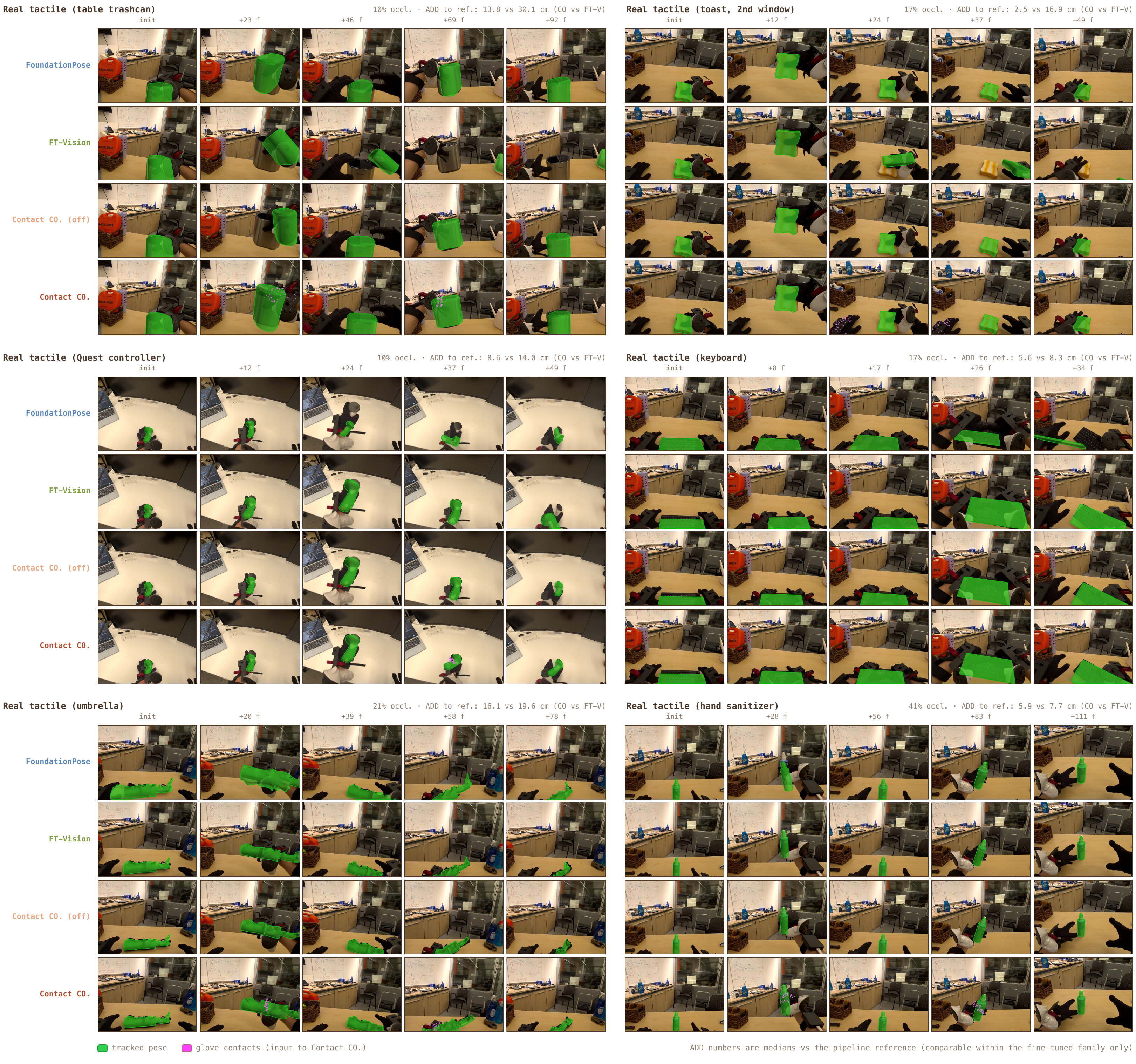}
  \caption{\textbf{Six additional real-tactile rollouts}, the snippets with the largest \method{} advantage over \ftvision in median distance to the pipeline reference (per-window numbers in the headers).
  The caveat of \cref{sec:app:wild} applies: no ground truth exists, and the reference favors stock FoundationPose, so the numbers are read within the identically fine-tuned family.
  Rows are models; columns are evenly spaced frames from the reference initialization; green: tracked pose; magenta: glove contacts given to \method{}; crops follow the \method{} track.
  \ftvision drifts off the trashcan, toast, and controller while \method{} stays on them; on some windows (toast, keyboard) the contact-trained model holds even with contact zeroed, showing that both the contact-aware fine-tuning and the live glove input contribute.}
  \label{fig:app:rollout-wild2}
\end{figure*}

\noindent\textbf{Qualitative analysis.}
\cref{fig:app:rollout-wild} shows the three recordings of the overview video.
On the perfume bottle at 92\% median occlusion, the bottle disappears almost entirely inside the grasp; the glove's contacts keep \method{} on it while the vision-only baselines drift along the palm.
On the glasses case, the baselines slide and rotate off the case as the fingers wrap it, while \method{} stays aligned.
On the toast, stock FoundationPose loses the object to the background, the vision-only fine-tune tilts off the slice, and \method{} stays flat on the bread.
The strongest single example in the full video set is the perfume segment at 0.90 occlusion, where \method{} is at 4.7\,cm from the reference while stock FoundationPose is at 17.9\,cm.
Beyond the three recordings of the video, \cref{fig:app:rollout-wild2} shows the six snippets with the largest \method{}\,$-$\,\ftvision separation in the reference distance (a comparison that is meaningful within the identically fine-tuned family), \eg a second toast window where \ftvision sits at 16.9\,cm from the reference while \method{} is at 2.5\,cm, and the table trashcan at 30.1 vs.\ 13.8\,cm.
On several of these windows the contact-trained model keeps most of its lead even with contact zeroed (visible in the third row), so part of the separation comes from the contact-aware fine-tuning itself and part from the live glove input.

\noindent\textbf{All videos.}
Our website (\website) hosts the per-recording comparison videos behind \cref{tab:wild} --- every recording rendered once per model with the predicted pose overlaid, plus combined four-model videos for the full-demo protocol --- alongside the narrated overview video (\cref{sec:app:video}).

\section{Overview video and qualitative rollouts}
\label{sec:app:video}

The narrated overview video on our website (\website, $\sim$4\,min) covers:
(1)~the problem --- pretrained FoundationPose losing three objects exactly during interaction, and its accuracy falling with occlusion over all test frames;
(2)~the insight --- the occluding hand touches the object, so contact is a 3D cue exactly when vision fails;
(3)~the method --- the FoundationPose refinement loop, the contact map $\kappa$ rasterized into both branch crops and moving with the grasp across a video, and the three injection variants;
(4)~animated versions of \cref{fig:main_results};
(5)~four motion-capture rollouts with live per-frame ADD;
(6)~the Quest~3 + Wuji collection system of \cref{fig:wild_setup}, including the live taxel readings and the taxel\,$>$\,0 contact rule;
and (7)~three real-tactile rollouts.

\begin{figure*}[p]
  \centering
  \includegraphics[width=0.98\textwidth]{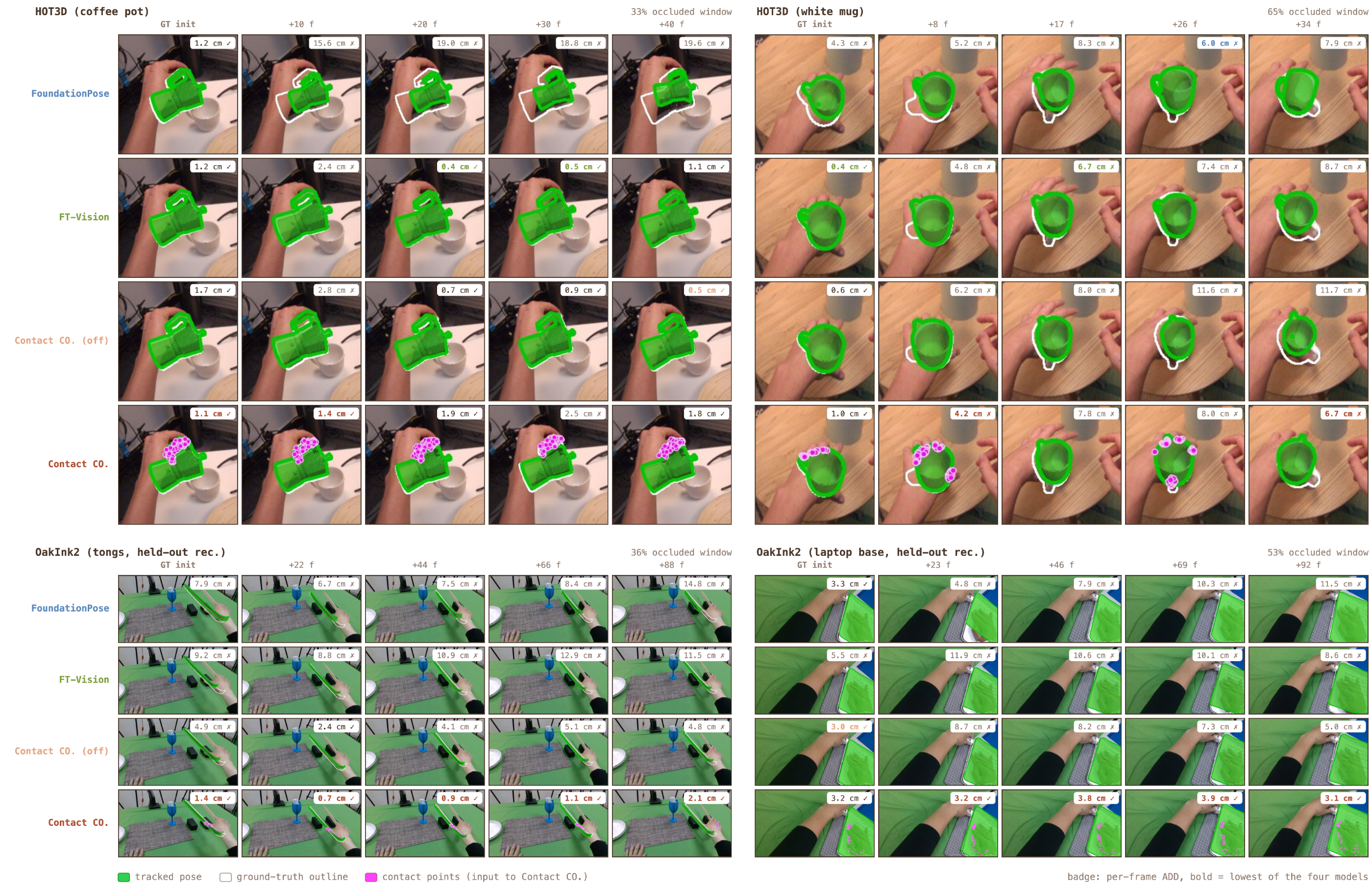}
  \caption{\textbf{Rollouts of the HOT3D and OakInk2 motion-capture windows in the overview video.}
  Rows are models; columns are evenly spaced frames of the window, starting from the shared ground-truth initialization.
  Green: tracked pose; white outline: ground truth; magenta: contact points given to \method{}
  Badges give the per-frame ADD (bold = lowest of the four models).
  Crops follow the \method{} track, so a track that leaves its crop has lost the object.
  The coffee pot shows the low-occlusion regime (fine-tuning suffices); tongs and laptop base show occlusion defeating the vision-only models; the 65\%-occluded mug is a failure case for all four models.}
  \label{fig:app:rollout-mocap}
\end{figure*}

\begin{figure*}[t]
  \centering
  \includegraphics[width=0.98\textwidth]{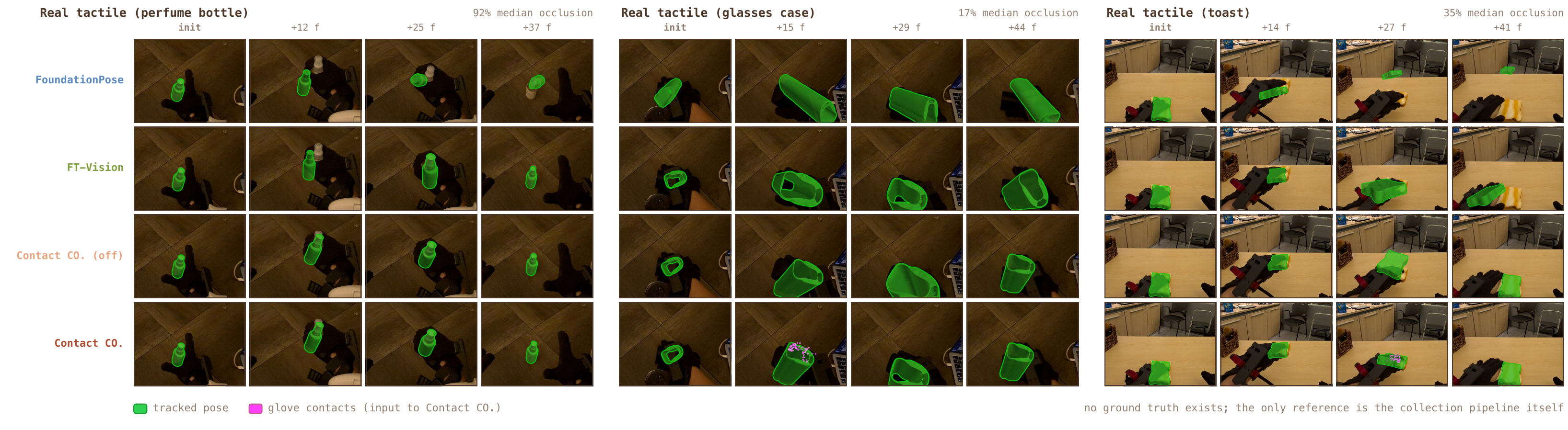}
  \caption{\textbf{Rollouts of the three real-tactile recordings in the overview video} (Wuji gloves + Quest~3, \cref{sec:experiments:wild}).
  Rows are models; columns are evenly spaced frames from the pipeline-reference initialization.
  Green: tracked pose; magenta: glove-taxel contacts given to \method{}
  No ground truth exists for these recordings (\cref{sec:app:wild}), so no error badges are shown; the comparison is visual.
  On the 92\%-occluded perfume bottle the vision-only baselines drift along the palm while the glove's contacts keep \method{} on the bottle; on the glasses case the baselines rotate off as the fingers wrap it; on the toast, stock FoundationPose loses the object entirely.}
  \label{fig:app:rollout-wild}
\end{figure*}

The tracked windows shown in the video are reproduced as frame strips in \cref{fig:app:rollout-mocap} (motion capture) and \cref{fig:app:rollout-wild} (real tactile).
All models start from the same initialization and receive the same RGB-D input; crops follow the \method{} track, so a baseline that leaves its crop has lost the object.
The mocap windows show the two regimes of \cref{sec:experiments:fp_comparison}:
on the coffee pot (33\% occluded), fine-tuning alone suffices --- all three fine-tuned models track it and contact neither helps nor hurts;
on the tongs and laptop base windows, occlusion defeats the vision-only models and only \method{} holds (window ADD$<$0.1d 100/98\% vs.\ 0/0\% for \ftvision).
The white mug at 65\% occlusion is a failure case we show deliberately: all four models drift once the hand fully wraps the mug, and contact only keeps the error lowest (6.7\,cm at the window end) without recovering the pose --- consistent with \cref{fig:main_results}c, where even \method{} solves only a third of strictly occluded windows.

\section{Loss and training details}
\label{sec:app:loss}

The distance field $d_\mathcal{M}$ of \cref{eq:contact_loss} is the object's signed distance function, precomputed on a $128^3$ voxel grid over the padded mesh bounds and queried trilinearly.
Distances inside the 5\,mm contact threshold are not penalized and the penalty is capped at 5\,cm,
\begin{equation}
  \mathcal{L}_\text{contact}=\frac{1}{|\mathcal{C}|}\sum_{\mathbf{c}_i\in\mathcal{C}}\min\!\Big(\big[\,|\phi(\hat{\mathbf{T}}^{-1}\mathbf{c}_i)|-\delta\,\big]_+,\;\gamma\Big),
  \label{eq:sdf_full}
\end{equation}
with $\phi$ the SDF, $\delta=5$\,mm, and $\gamma=5$\,cm.
Inside $\mathcal{L}_\text{pose}$ the rotation term is weighted $\lambda_\text{rot}=0.1$; at $\lambda=1$ the contact term contributes about 20\% of the total loss.
The scorer is fine-tuned for 40k steps with FP's pairwise ranking loss and the same seventh input channel.
Optimization extras: 500 warm-up steps, gradient clipping at 1.0, bf16, no weight decay.
Contact-augmentation parameters (\cref{sec:method:train}): per-point jitter $\sigma\sim\mathcal{U}(0,6\,\text{mm})$, whole-patch shift $\sigma\sim\mathcal{U}(0,5\,\text{mm})$, up to half of the points dropped; spurious clusters of up to six points, 2--8\,cm from the object surface.